\documentclass{article}

\usepackage{iftex}
\ifPDFTeX
  \usepackage{iclr2027_conference,times}
\else
  \usepackage{iclr2027_conference}
\fi
\usepackage{amsmath,amsfonts,bm}

\def\eqref#1{equation~\ref{#1}}
\def\plaineqref#1{\ref{#1}}
\def\1{\bm{1}}

\DeclareMathAlphabet{\mathsfit}{\encodingdefault}{\sfdefault}{m}{sl}
\SetMathAlphabet{\mathsfit}{bold}{\encodingdefault}{\sfdefault}{bx}{n}

\usepackage{amsmath,amssymb}
\usepackage{array}
\usepackage{booktabs}
\usepackage{graphicx}
\usepackage{microtype}
\usepackage[table]{xcolor}  %
\usepackage[hidelinks]{hyperref}
\usepackage{url}

\makeatletter
\newcommand{\tablecaption}[2]{{\def\@captype{table}\caption{#1}\label{#2}}}
\makeatother

\AddToHook{cmd/@makecol/before}{%
  \ifnum\value{page}=\getpagerefnumber{fig:architecture}\relax
    \raggedbottom
  \fi
}

\title{Touch Has Memory: Learning Shared\\
Response Models for Few-Shot Calibration\\
of Soft Tactile Sensors}

\author{Gongbo Yang$^{1,2}$, Saeid Soltanian$^{1,2}$, Amir Servati$^{1,2}$,
Peyman Servati$^{1,2,\dagger}$\\
$^{1}$University of British Columbia \quad $^{2}$Texavie\\
$^{\dagger}$Correspondence: \texttt{peymans@ece.ubc.ca}}

\iclrfinalcopy

\newif\ifarxivcopy \arxivcopytrue

\begin{document}

\maketitle
\ifarxivcopy\lhead{}\renewcommand{\headrulewidth}{0pt}\fi

\begin{abstract}

Maintaining accurate force estimation continuously after calibration is challenging for soft tactile
sensors, whose responses vary across sensors and depend on loading history. For large-scale
manufacturing, the challenge is to capture these history-dependent responses with expressive
models while keeping local calibration effort low. We present a few-shot
calibration framework that separates shared response modeling from local output calibration.
We use four response models:
static, path-dependent, temporal relaxation, and hysteresis. Each predicts normal contact force
through a compact neural readout. We train the models independently on source recordings, using
initial segments for calibration and later segments to optimize force prediction. At each new
sensing location, we freeze the models and use a few initial force references to calibrate
their output combination. After calibration, all
model and calibration parameters remain fixed, while local memory states update causally from
the incoming electrical data stream, enabling force estimation without further force references. We
evaluate the framework at twelve sensing locations across three tactile sensor arrays excluded from
training, each containing 48 sensing elements. With three fitting references selected by force,
our framework achieves an overall RMSE of 0.383\,N under
full-window calibration, outperforming the evaluated
external baselines. These results suggest that shared response models can support accurate force
estimation under changing loading conditions while limiting local learning to output calibration.

\end{abstract}

\section{Introduction}
\label{sec:introduction}

Calibration of soft tactile sensors should support accurate force estimation
throughout operation. This is challenging because the relationship
between digital readings and applied force varies across sensors and depends
on how each sensor has been loaded. For large-scale manufacturing of tactile
sensor arrays \citep{yang2026touchatlas}, calibration should require only a few force references at each
new sensing location.

Similar sensor readings can correspond to different forces depending on the preceding
loading and unloading stages \citep{kim2020adaptive,li2026calibration}.
Calibration therefore needs to address both differences across
sensing locations and the effects of loading history.
Capturing these history-dependent responses requires expressive models,
but learning them at each new sensing location from only a few force references
poses an additional challenge.

Prior work has explored both history-dependent modeling and calibration
transfer for soft sensors. \citet{kim2020adaptive} combine a time-delay neural
network with domain adaptation based on optimal transport to calibrate soft
sensors across devices and during long-term use. GenForce transfers force
prediction across tactile sensors by learning mappings between marker
representations from location-paired data
\citep{chen2026genforce}. \citet{li2026calibration} develop a calibration
framework for soft strain sensors that addresses nonlinearity, hysteresis,
cycling attenuation, and batch inconsistency. Methods such as CAVIA and CoDA
adapt shared models through low-dimensional context variables
\citep{zintgraf2019cavia,kirchmeyer2022coda}. We thus ask whether response models
learned from source tactile arrays can be reused at new sensing locations through
few-shot output calibration. After calibration, the shared models and fitted
calibration parameters remain fixed, while force estimation uses only current
and past sensor readings.

\begin{figure}[t]
    \centering
    \includegraphics[width=\linewidth]{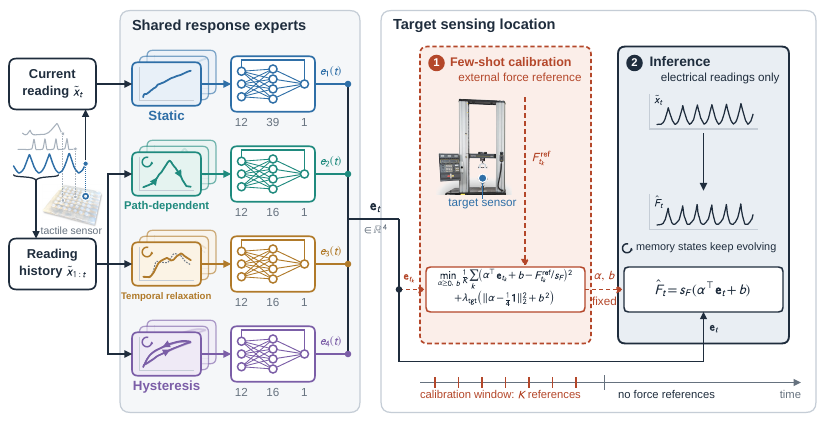}
    \caption{Overview of few-shot calibration with shared response experts.
    Left: the static expert uses current digital readings, while other experts
    encode reading history in local memory states. Each expert predicts
    normalized force $e_j(t)$ through an
    independently trained neural readout.
    Right: (1) few-shot calibration uses $K$ initial force references to fit
    four nonnegative mixture coefficients $\boldsymbol\alpha$ and an offset
    $b$. (2) The calibrated mixture converts digital readings into force
    estimates. Parameters stay fixed while memory states evolve.
    $\tilde{x}_t$ denotes the digital reading, and $\widehat F_t$ the
    predicted force.}
    \label{fig:architecture}
\end{figure}

We present a framework for few-shot calibration that separates shared response
modeling from local output calibration (Figure~\ref{fig:architecture}).
The shared response models, referred to as experts, represent static,
path-dependent, temporal relaxation, and hysteretic responses.
Each model uses a compact neural network to map its response representation to force.
We train each model independently, using initial
segments for calibration and later segments to optimize force prediction.
At each target location,
the expert library remains fixed, while a regularized output combination
is calibrated using a small set of initial force references. After calibration, all
parameters remain fixed, while local memory states update causally from
incoming sensor readings.

We evaluate the framework on three tactile sensor
arrays excluded from training. Each array contains 48 sensing elements (taxels),
and our evaluation covers twelve tested sensing locations across the three arrays.
With only three fitting references, our framework achieves an overall RMSE of
0.383\,N under full-window calibration and 0.407\,N
under short-window calibration, outperforming the evaluated external baselines.
The paper makes three contributions:
\begingroup
\setlength{\topsep}{3pt}
\setlength{\partopsep}{0pt}
\setlength{\itemsep}{2pt}
\setlength{\parsep}{0pt}
\begin{enumerate}
  \item \textbf{Shared response modeling.}
  We learn shared response models and calibrate only their output combination
  at each new sensing location.
  \item \textbf{Learning for prediction after calibration.}
  We train each model independently using force prediction errors after few-shot calibration.
  \item \textbf{Evaluation under changing loading conditions.}
  We demonstrate accurate force estimation under changing loads without further
  force references after calibration.
\end{enumerate}
\endgroup

\section{Related Work}
\label{sec:related}

\paragraph{Physical response modeling.}
Physical response models describe nonlinear responses and loading history through
hysteresis models and learned dynamics. Examples include Duhem-based
compensation for CNT/PDMS force sensors \citep{kim2017hysteresis},
rate-dependent compensation for piezoresistive strain sensors
\citep{oliveri2019model}, and LSTM models of piezoelectric actuators
\citep{liu2019lstm}. Differentiable Preisach models integrate structured memory
with learning for accelerator magnets \citep{roussel2022differentiable}. More
broadly, SINDy learns sparse dynamical models \citep{brunton2016sindy}, while
APHYNITY learns constrained corrections to incomplete physical models
\citep{yin2021aphynity}. We learn response models from source recordings and
reuse them across sensing locations.

\paragraph{Cross-sensor transfer and calibration.}
Cross-sensor calibration draws on signal alignment, physical modeling, and
shared representations. \citet{kim2020adaptive} combine a time-delay neural
network with optimal transport for cross-sensor calibration and long-term use,
using unlabeled target signals. \citet{li2026calibration} address hysteresis,
nonlinearity, cyclic attenuation, and batch variation through hierarchical
physics-guided calibration of soft strain sensors. GenForce transfers force
prediction across tactile sensors through shared marker representations and
material compensation \citep{chen2026genforce}. Our work studies how shared
response models can be reused through calibration with a few initial force
references. After calibration, we estimate force from sensor readings alone.

\paragraph{Few-shot adaptation of shared models.}
Few-shot methods often adapt a small set of parameters within a shared model.
CAVIA updates task-specific context variables while keeping network weights
fixed \citep{zintgraf2019cavia}, and CoDA adapts shared dynamics to new physical
systems through low-dimensional context \citep{kirchmeyer2022coda}.
\citet{chakrabarty2025metasysid} use meta-learning to adapt physically
constrained neural state-space models. \citet{bertinetto2019closedform}
differentiate through closed-form ridge regression to learn representations for
few-shot adaptation. We differentiate through calibration to improve later force
prediction. At new sensing locations, we calibrate only the output combination
of the fixed response models.

\paragraph{Predictor combination.}
Mixtures of experts combine specialist predictions through an input-dependent
gating network \citep{jacobs1991adaptive}, while stacked regression estimates
nonnegative combination weights from cross-validation predictions
\citep{breiman1996stacked}. \citet{calandra2015torque} use
a mixture-of-contacts model to learn contact contributions to inverse dynamics
for torque control. Our framework uses predictor combination to calibrate shared
models of static and history-dependent sensor responses. Initial force references determine the
combination coefficients, which remain fixed during subsequent force estimation
while the models' memory states continue to update.

\section{Problem Setup}
\label{sec:problem}

\paragraph{Sensor arrays and target sensing locations.}
\label{sec:problem-sensors}

We study few-shot calibration of soft tactile sensors for continued force
estimation.
Let $i=(d,\ell)$ denote sensing location $\ell$ on physical tactile array $d$.
A sensing location is one sensing element (taxel) of an array, and
each recording loads a single taxel.
At sample index $t$, $x_{i,t}\in\mathbb{R}$ is the digital reading,
$\tau_{i,t}$ is its timestamp in seconds, and $F_{i,t}\in\mathbb{R}$ is
the reference normal force in newtons. The reading history with
timestamps is
$H_{i,t}=((x_{i,u},\tau_{i,u}))_{u=1}^{t}$.
Shared model parameters $\theta$ are learned from source recordings,
using synchronized reference forces as ground truth. We calibrate each target independently.

\paragraph{Few-shot initial calibration.}
\label{sec:problem-calibration}

Let $\mathcal W_i$ denote the sample indices in an initial calibration
window of duration $\Delta_i^{\mathrm{cal}}$ seconds, ending at index $c_i$.
Calibration uses $K_i>0$ force references at distinct indices:
\begin{equation}
    \mathcal C_i = \{(t_j,F_{i,t_j})\}_{j=1}^{K_i},
    \qquad t_j\in\mathcal W_i,
    \label{eq:sparse-force-references}
\end{equation}
The calibration procedure $\mathcal A_\theta$ uses $H_{i,c_i}$ and $\mathcal C_i$
to fit local output calibration parameters $\phi_i$, while keeping $\theta$ fixed:
\begin{equation}
    \phi_i = \mathcal A_\theta(H_{i,c_i},\mathcal C_i).
    \label{eq:location-calibration}
\end{equation}
In this study, few-shot refers to parameter fitting with $K_i$ force references.
We collect ground-truth force measurements during the initial segment to detect
contact and select references.

\begin{figure}[t]
    \centering
    \includegraphics[width=\linewidth]{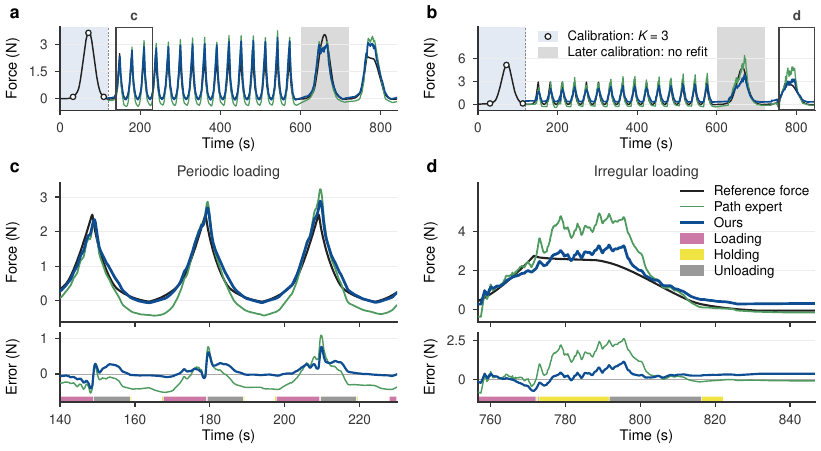}
    \caption{Force estimation after initial calibration.
    \textbf{a, b,} Full recordings from two sensing locations, using
    full-window calibration ($K=3$). Grey bands mark later calibration
    actions without refitting. \textbf{c, d,} Enlarged views of the boxed
    periodic and final irregular loading segments in \textbf{a} and
    \textbf{b}, respectively. Each excerpt compares predictions from the
    mixture and path expert with the reference force. Lower plots show
    prediction errors, with coloured strips indicating loading, holding,
    and unloading states. Five-sample centered averages are used only
    to display predictions.}
    \label{fig:moe-temporal-prediction}
\end{figure}

\paragraph{Force estimation after calibration.}
\label{sec:problem-prediction}

After calibration, force estimation uses only the observed reading history:
\begin{equation}
    \widehat F_{i,t}=f_{\theta,\phi_i}(H_{i,t}),
    \qquad t>c_i.
    \label{eq:post-calibration-prediction}
\end{equation}
Both $\theta$ and $\phi_i$ remain fixed, while local memory states update
causally from incoming readings.
Section~\ref{sec:method} describes the estimator and calibration
procedure; Section~\ref{sec:experiments} details the evaluation and metrics.

\newpage
\section{Method}
\label{sec:method}

We build four shared response models, which we refer to as experts.
The neural networks are trained on source data, while calibration at each target
sensing location is restricted to their output combination (Figure~\ref{fig:architecture}).

\subsection{Shared response expert library}
\label{ssec:shared-response-experts}

Each expert uses a fixed response representation and a trainable neural
readout. The static expert uses the current digital reading, while the other
experts capture path dependence, temporal relaxation, and hysteresis from
reading history.
We normalize digital readings using a scaler fitted to the training data,
yielding $\tilde x_{i,t}$. Let $v_{i,t}=\tanh\tilde x_{i,t}$,
$\Delta\tilde x_{i,t}=\tilde x_{i,t}-\tilde x_{i,t-1}$, and
$\Delta\tau_{i,t}=\tau_{i,t}-\tau_{i,t-1}$.
For expert $j$, $\mathbf z_{i,t}^{(j)}\in\mathbb R^8$ denotes its
representation-specific feature vector, with components indexed by $k$.

\paragraph{Static representation.}
This expert uses $z_{i,t,k}^{(1)}=\tanh[1.5(\tilde x_{i,t}-\xi_k)]$,
where $\xi_k$ are fixed centers.
It represents the memoryless response curve, to which the other experts
add history.

\paragraph{Path-dependent representation.}
The path expert encodes the direction of sensor reading changes in local
memory states, with $\beta_k$ controlling memory decay as the reading changes:
\begin{equation}
    \begin{aligned}
    \rho_{i,t,k}&=\exp(-\beta_k|\Delta\tilde x_{i,t}|),\\
    m_{i,t,k}&=\rho_{i,t,k}m_{i,t-1,k}
       +(1-\rho_{i,t,k})\operatorname{sgn}(\Delta\tilde x_{i,t}),
    \qquad z_{i,t,k}^{(2)}=m_{i,t,k}.
    \end{aligned}
    \label{eq:local-path-memory}
\end{equation}
The memory decays with the distance the reading has travelled, not with
elapsed time, so $m_{i,t,k}$ indicates the current loading or unloading
branch independently of loading speed.
\paragraph{Temporal relaxation representation.}
The temporal relaxation expert tracks sensor readings using memory states
$q_{i,t,k}$ with time constants $T_k$, and uses $v_{i,t}-q_{i,t,k}$ to
capture deviations from recent history:
\begin{equation}
    \begin{aligned}
    \gamma_{i,t,k}&=\exp(-\Delta\tau_{i,t}/T_k),\\
    q_{i,t,k}&=\gamma_{i,t,k}q_{i,t-1,k}+(1-\gamma_{i,t,k})v_{i,t},
    \qquad z_{i,t,k}^{(3)}=v_{i,t}-q_{i,t,k}.
    \end{aligned}
    \label{eq:local-temporal-memory}
\end{equation}
The deviation is largest immediately after the reading changes and
decays with time constant $T_k$ once the reading settles, which mirrors
creep and stress relaxation in soft materials. It is the only
representation whose memory evolves with elapsed time.
\paragraph{Hysteresis representation.}
The hysteresis expert encodes loading and unloading history using eight
play operators with different thresholds \citep{chen2013hybrid}:
\begin{equation}
    p_{i,t,k}=\max\!\left\{\tilde x_{i,t}-r_k,
       \min\{\tilde x_{i,t}+r_k,p_{i,t-1,k}\}\right\},
    \qquad z_{i,t,k}^{(4)}=\frac{\tilde x_{i,t}-p_{i,t,k}}{r_k}.
    \label{eq:local-play-memory}
\end{equation}
The normalized differences between the input and these memory states form
the hysteresis features. Each state $p_{i,t,k}$ holds its value while the reading stays
within $r_k$ of it and otherwise trails the reading at distance $r_k$.
The eight thresholds thus resolve loading reversals at different
amplitude scales. All representation parameters, including the positive
scales $\beta_k,T_k,r_k$, remain fixed during training and calibration
(values in Appendix~\ref{app:expert-features}).

\paragraph{Independent neural readouts.}
For expert $j$, we concatenate
$[1,\tilde x_{i,t},v_{i,t},\tilde x_{i,t}v_{i,t}]^\top$ with
$\mathbf z_{i,t}^{(j)}$ to form $\mathbf r_{i,t}^{(j)}\in\mathbb R^{12}$.
Its independently trained readout predicts normalized force:
\begin{equation}
    e_{i,t}^{(j)}=g_{\theta_j}(\mathbf r_{i,t}^{(j)})
      =\mathbf c_j^{\top}\mathbf r_{i,t}^{(j)}
       +\mathbf w_j^{\top}\tanh(W_j\mathbf r_{i,t}^{(j)}+\mathbf d_j)
       +d_{0,j}.
    \label{eq:shared-memory-readout}
\end{equation}
Here, $\theta=\{\theta_j\}_{j=1}^4$ comprises 1,270 shared readout parameters.
We keep the expert library compact for inference across tactile arrays.
A fixed force scale $s_F>0$, computed from training data, converts normalized
predictions to newtons.

\subsection{Learning shared experts}
\label{ssec:learning-after-calibration}

We train each expert to predict force after few-shot calibration.
Each episode uses an initial reference set $\mathcal C$ and a later
prediction segment $\mathcal Q$ from the same source recording.
We compute memory states from the full preceding reading history.
Let $y_t=F_t/s_F$ denote the normalized reference force.
For each expert $j$, we fit a temporary gain $a_j$ and normalized
offset $d_j$ on $\mathcal C$. We call this the episode-level affine fit,
to distinguish it from the target calibration of
Section~\ref{ssec:few-shot-expert-combination}. It solves
\begin{equation}
    (\widehat a_j,\widehat d_j)=\arg\min_{a,d}
    \sum_{(t,F_t)\in\mathcal C}\omega_t
       (a e_t^{(j)}+d-y_t)^2
       +\lambda_{\mathrm{src}}\bigl((a-1)^2+d^2\bigr),
    \label{eq:source-affine-calibration}
\end{equation}
where $\omega_t\ge0$, $\sum_{(t,F_t)\in\mathcal C}\omega_t=1$, and
$\lambda_{\mathrm{src}}>0$. We obtain $(\widehat a_j,\widehat d_j)$ using
a differentiable linear solver \citep{bertinetto2019closedform}.
Each expert independently minimizes the following loss on $\mathcal Q$,
with normalized sample-duration weights $\nu_t\ge0$ satisfying
$\sum_{t\in\mathcal Q}\nu_t=1$:
\begin{equation}
    \mathcal L_j(\theta_j)=\mathbb E_{\mathrm{episode}}\!\left[
       \sum_{t\in\mathcal Q}\nu_t\left\{
       0.75(\widehat a_j e_t^{(j)}+\widehat d_j-y_t)^2
       +0.25(e_t^{(j)}-y_t)^2\right\}\right].
    \label{eq:calibration-aware-training}
\end{equation}
The first term promotes accurate prediction after adaptation, while the
second anchors the expert outputs to the normalized force targets.
We update only $\theta_j$, propagating gradients through the readout and
the affine-fit solve. The temporary gain and offset are discarded after each
episode.

\subsection{Few-shot calibration and causal prediction}
\label{ssec:few-shot-expert-combination}
\label{ssec:causal-mixture-inference}

\paragraph{Local output calibration.}
At target location $i$, we freeze $\theta$ and process $H_{i,c_i}$ to obtain
the expert predictions
$\mathbf e_{i,t}=[e_{i,t}^{(1)},\ldots,e_{i,t}^{(4)}]^\top$ at the reference
times. Using the $K_i$ force references in $\mathcal C_i$, we fit
\mbox{$\phi_i=(\boldsymbol\alpha_i,b_i)$}, with four nonnegative coefficients and
an unconstrained offset:
\begin{equation}
    (\boldsymbol\alpha_i,b_i)=
       \arg\min_{\boldsymbol\alpha\ge0,\,b}\;
       \frac{1}{K_i}\sum_{(t,F_{i,t})\in\mathcal C_i}
       \left(\boldsymbol\alpha^{\top}\mathbf e_{i,t}
         +b-\frac{F_{i,t}}{s_F}\right)^2
       +\lambda_{\mathrm{tgt}}\left(
          \left\|\boldsymbol\alpha-\tfrac14\mathbf1\right\|_2^2
          +b^2\right).
    \label{eq:few-shot-calibration-objective}
\end{equation}
The coefficient sum can vary to adjust the overall gain. The regularizer
favors coefficients of $1/4$ and a zero offset to stabilize calibration
with few references. With
$\lambda_{\mathrm{tgt}}>0$, the objective remains strictly convex even with
only three references, yielding a unique calibration solution.

\paragraph{Causal force estimation.}
For $t>c_i$, the calibrated mixture predicts force as
\begin{equation}
    \widehat F_{i,t}=s_F\bigl(\boldsymbol\alpha_i^{\top}
       \mathbf e_{i,t}+b_i\bigr).
    \label{eq:few-shot-mixture-prediction}
\end{equation}

For each incoming sensor reading, we update the memory states and compute
force predictions using all four neural networks. States carry over from calibration, while
$\theta$ and $\phi_i$ remain fixed.

\section{Experiments}
\label{sec:experiments}

We evaluate whether shared response models support accurate force estimation
at sensing locations on new arrays after few-shot output calibration. We then examine how the
number of fitting references, loading conditions, expert combination, and
source training affect prediction.

\begin{table}[!b]
    \centering
    \small
    \setlength{\tabcolsep}{4pt}
    \caption{RMSE (N), averaged equally across target arrays.
    All settings are evaluated on the same samples after the full calibration window.
    Time-based selection also uses this window for calibration.
    Methods using target force labels share $K=3$ references within each setting;
    $^\dagger$ denotes methods using no target force labels for adaptation.
    Reduction reports the relative RMSE reduction of Ours versus each baseline.
    Underlining marks the best external baseline.}
    \label{tab:baselines}
    \begin{tabular*}{\linewidth}{@{\extracolsep{\fill}}lrrrrr@{}}
\toprule
& \multicolumn{2}{c}{Full window} & \multicolumn{2}{c}{Short window ($\le$30~s)} & Time-based selection \\
\cmidrule(lr){2-3}\cmidrule(lr){4-5}\cmidrule(l){6-6}
Method & RMSE & Reduction & RMSE & Reduction & RMSE \\
\midrule
\multicolumn{6}{@{}l}{\textit{Physics model}} \\
\quad Classical PI & 0.821 & 53\% & 0.638 & 36\% & 0.751 \\
\addlinespace[2pt]
\multicolumn{6}{@{}l}{\textit{Learned features}} \\
\quad Raw + GRU & 1.041 & 63\% & 0.975 & 58\% & 0.905 \\
\quad Concat features + MLP & 0.778 & 51\% & 0.930 & 56\% & 0.656 \\
\quad Concat features + GRU & 0.743 & 48\% & 1.401 & 71\% & \underline{0.590} \\
\addlinespace[2pt]
\multicolumn{6}{@{}l}{\textit{Adaptation}} \\
\quad TDNN + OT$^\dagger$ \citep{kim2020adaptive} & 0.681 & 44\% & 0.857 & 53\% & 0.681 \\
\quad D\_Former$^\dagger$ \citep{li2026calibration} & 0.961 & 60\% & 0.961 & 58\% & 0.961 \\
\quad CAVIA \citep{zintgraf2019cavia} & \underline{0.657} & 42\% & \underline{0.615} & 34\% & 0.604 \\
\midrule
\textbf{Ours} & \textbf{0.383} & --- & \textbf{0.407} & --- & \textbf{0.426} \\
\bottomrule
\end{tabular*}

\end{table}

\subsection{Experimental setup}
\label{ssec:few-shot-evaluation}

\paragraph{Data and model selection.}
We collected about 9 hours of recordings in total. We train on data from
four source tactile arrays and construct training episodes using
sliding windows. Evaluation covers 19 long recordings at 12 tested sensing locations
on three additional tactile arrays. Each target array contains 48 sensing elements
(taxels). Reference forces are measured at 10~Hz using
an Instron 5969 equipped with a 50~N load cell.
Digital readings are then synchronized offline with
force references, causally filtered, and sampled at 5~Hz
(Appendix~\ref{app:target-data} gives the force ranges and loading rates).
Data from the evaluation arrays are not used when training the shared response models.
Baseline hyperparameters are selected using validation on source tactile arrays
and held fixed during target evaluation (Appendix~\ref{app:baseline-details}).

\paragraph{Baselines.}
We compare a Prandtl--Ishlinskii (PI) model pretrained on source data, a
raw-signal GRU, concatenated-feature MLP and GRU models, TDNN+OT
\citep{kim2020adaptive}, D\_Former \citep{li2026calibration}, and CAVIA
\citep{zintgraf2019cavia}. For the configurations in Table~\ref{tab:baselines},
target calibration fits the PI coefficients, an output gain and offset for
the GRUs, the MLP output layer, or the CAVIA context vector.
TDNN+OT adapts using unlabeled target readings, while D\_Former is evaluated
without target parameter updates.

\paragraph{Calibration and evaluation.}
Each recording is calibrated independently using $K=3$ fitting references
in the main comparison and $K=1,\ldots,32$ in the budget study.
We compare the full initial calibration window with a short window lasting
up to 30~s after contact detection, ending no later than the full window.
Default force-based selection uses a 0.1~N contact threshold and selects
evenly spaced ranks among time-ordered samples above it.
As an ablation study, time-based selection uses three references at preset
times within the full window, without force-based contact detection,
screening, or replacement.
$K$ counts only the force references used for fitting.
All methods share the same preprocessing and window definitions, and
methods using $K$ references receive identical reference indices.
All settings are evaluated on the same samples after the full window, with no further
fitting. We report time-weighted RMSE (N), averaging seeds within recordings,
repeat recordings within locations, and locations within arrays, then averaging
target arrays equally. Appendix~\ref{app:implementation} gives the window and preprocessing
details.
Calibration itself uses only the $K$ (time, force) pairs. The
continuous force recording serves two other purposes. It is the ground
truth for evaluation, and under force-based selection it is also used to
detect contact and to select the references
(Appendix~\ref{app:calibration-requirements}).
Appendix~\ref{app:uncertainty}
reports 95\% bootstrap confidence intervals over training seeds and sensing
locations, seed standard deviations, and paired comparisons across the 12
locations for all $K=3$ results.

\subsection{Comparison with baseline methods}
\label{ssec:target-main}
\label{ssec:target-subsequent}

With force-based selection and $K=3$, our method achieves the lowest RMSE in
Table~\ref{tab:baselines} under both calibration windows: 0.383~N with
the full window and 0.407~N with the short window. These errors are
respectively 41.8\% and 33.9\% lower than those of CAVIA, the best-performing
external baseline in Table~\ref{tab:baselines} under both settings.
The 95\% confidence interval of the difference from every external
baseline excludes zero under both windows, and our RMSE is lower at 11 or
12 of the 12 locations (Appendix~\ref{app:uncertainty}). Across training
seeds, the standard deviation of our RMSE is 0.012~N, compared with
0.083~N for CAVIA.

Under full-window calibration with force-based selection, our method achieves lower mean RMSE than
each external baseline in Table~\ref{tab:baselines} on all three tactile arrays,
with RMSE for individual arrays ranging from 0.303 to 0.523~N.
Table~\ref{tab:baseline-variants} reports additional adaptation variants.
For the raw-signal GRU, last-layer adaptation yields a full-window RMSE
of 0.622~N, below CAVIA's 0.657~N, but a short-window RMSE of 1.927~N.
The mixture has lower mean RMSE than all of these external configurations
under both windows.
The concatenated-feature models use the same 36 features and the same
training objective as our experts. On leave-one-array-out source validation
($K=16$), the MLP with last-layer adaptation reaches 0.183~N, below our
0.272~N. On the target arrays it reaches 0.553~N, compared with our
0.382~N, so a single network over all features fits the source arrays
better but transfers worse (Appendix~\ref{app:concat-gap}).

\begin{figure}[!htbp]
    \centering
    \includegraphics[width=\linewidth]{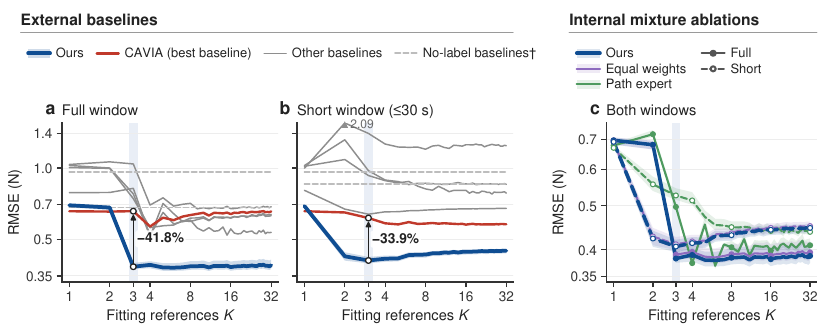}
    \caption{Force-estimation performance versus the number of fitting references $K$.
    \textbf{a, b,} Our method compared with external baselines under full- and
    short-window calibration, respectively. \textbf{c,} Comparison of the path
    expert, an equal-weight mixture, and our mixture with locally fitted weights.
    Solid and dashed lines indicate full- and short-window calibration,
    respectively. Errors are RMSE (N), and both axes are logarithmic.
    Shaded columns mark $K=3$ (Table~\ref{tab:baselines}); arrows in
    \textbf{a, b} show relative RMSE reductions versus CAVIA.
    $^\dagger$ indicates methods using no target force labels for adaptation.}
    \label{fig:moe-calibration-budget}
\end{figure}

\subsection{Few-shot calibration}
\label{ssec:target-budgets}

With full-window calibration, RMSE is 0.383~N using three fitting references
and 0.382~N using sixteen, with little change over $K=3,\ldots,32$
(Figure~\ref{fig:moe-calibration-budget}a). Under short-window calibration,
more references do not consistently lower error: RMSE is 0.407~N at $K=3$
and 0.443~N at $K=16$ (Figure~\ref{fig:moe-calibration-budget}b).
The reason is that the short window covers only the initial loading
ramp. Denser references are therefore less spread in force, and with a
fixed regularization strength the fitted gain shrinks towards its prior
value of one (Appendix~\ref{app:short-window}).
Reference sets are selected separately for each $K$. Our method outperforms
all evaluated external baselines for $K=3,\ldots,32$ with the full window
and $K=2,\ldots,32$ with the short window; CAVIA performs best at the
smaller budgets.

The mixture outperforms both the path expert and an equal-weight mixture
at $K=3$ under both windows (Figure~\ref{fig:moe-calibration-budget}c).
Its advantage depends on the reference budget: the path expert achieves
slightly lower RMSE at $K=4$ and $K=6$ under full-window calibration.

With time-based selection, three references yield an RMSE of 0.426~N,
compared with 0.383~N using force-based selection (Table~\ref{tab:baselines}).
Equal weights and the path expert yield 0.431 and 0.445~N, respectively.
Offline synchronization and force interpolation remain unchanged
(Appendix~\ref{app:implementation}).
Perturbing the three references shows that timing errors of $\pm2$~s
increase RMSE by at most 0.015~N and force noise of 0.2~N by at most 0.006~N
(Appendix~\ref{app:calibration-requirements}).

\subsection{Force estimation under changing loading conditions}
\label{ssec:loading-conditions}

After initial calibration, model parameters remain fixed while memory
states update with incoming readings. We evaluate force estimation on
two subsets: Rapid, comprising loaded samples ($F>0.1$~N) with an
absolute force change exceeding 0.5~N over one second; and Irregular,
the recorded segment of simulated free-form pressing. These subsets
can overlap.

\begin{table}[t]
    \centering
    \small
    \setlength{\tabcolsep}{4pt}
    \renewcommand{\arraystretch}{0.9}
    \caption{Expert and mixture ablations at $K=3$ (RMSE in N).
    Single experts and equal weights fit gain and offset;
    expert removal refits the remaining coefficients and offset.
    MLP16 static readout is the same model as Ours, except that the
    static expert is smaller, with 16 hidden units and not 39.
    $^{*}$Full window. Bold marks column minima;
    \textcolor[HTML]{0F4D92}{blue}/\textcolor[HTML]{C0392B}{red} shading
    indicates lower/higher RMSE than Ours.}
    \label{tab:moe-main}
    \label{tab:moe-supplement}
    \label{tab:moe-diagnostics}
    \vspace{4pt}
    \fontsize{8}{9}\selectfont  %
    \begin{tabular}{@{}lcccc}
\toprule
Method & Full window & Short window ($\le$30~s) & Rapid$^{*}$ & Irregular$^{*}$ \\
\midrule
\multicolumn{5}{@{}l}{\textit{Individual experts}} \\
\quad Static expert & \cellcolor[HTML]{DC928A}0.8087 & \cellcolor[HTML]{E09D96}0.7413 & \cellcolor[HTML]{DE9790}1.1170 & \cellcolor[HTML]{DC928A}1.2332 \\
\quad Path expert & \cellcolor[HTML]{EDC8C4}0.4972 & \cellcolor[HTML]{EEC8C5}0.5268 & \cellcolor[HTML]{E2A49E}0.9956 & \cellcolor[HTML]{DF9992}0.7060 \\
\quad Temporal relaxation expert & \cellcolor[HTML]{DC928A}0.7664 & \cellcolor[HTML]{E4ACA6}0.6527 & \cellcolor[HTML]{DC928A}1.6825 & \cellcolor[HTML]{DC928A}0.7626 \\
\quad Hysteresis expert & \cellcolor[HTML]{E8B6B1}0.5673 & \cellcolor[HTML]{DC928A}0.8187 & \cellcolor[HTML]{E9BAB5}0.8369 & \cellcolor[HTML]{DC928A}0.9002 \\
\addlinespace[2pt]
\multicolumn{5}{@{}l}{\textit{Expert combinations}} \\
\quad Equal weights & \cellcolor[HTML]{FCF6F5}0.3904 & \cellcolor[HTML]{FDF9F9}0.4114 & \cellcolor[HTML]{FCF5F5}0.5967 & \cellcolor[HTML]{F6F9FB}0.3713 \\
\quad MLP16 static readout & \cellcolor[HTML]{FEFCFC}0.3844 & \cellcolor[HTML]{FEFCFC}0.4083 & \cellcolor[HTML]{F5F8FB}0.5742 & \cellcolor[HTML]{F9FBFC}0.3736 \\
\quad \textbf{Ours} & 0.3829 & \textbf{0.4068} & 0.5837 & 0.3766 \\
\addlinespace[2pt]
\multicolumn{5}{@{}l}{\textit{Expert removal}} \\
\quad w/o static & \cellcolor[HTML]{FAFBFD}0.3802 & \cellcolor[HTML]{FBF2F1}0.4212 & \cellcolor[HTML]{EDF2F7}0.5610 & \cellcolor[HTML]{D8E2ED}0.3329 \\
\quad w/o path & \cellcolor[HTML]{FBF2F1}0.3963 & \cellcolor[HTML]{F7E7E5}0.4410 & \cellcolor[HTML]{EEF2F7}0.5617 & \cellcolor[HTML]{D7E1ED}0.3322 \\
\quad w/o temporal relaxation & \cellcolor[HTML]{F5F8FB}\textbf{0.3764} & \cellcolor[HTML]{FCF5F4}0.4164 & \cellcolor[HTML]{DFE8F1}\textbf{0.5334} & \cellcolor[HTML]{FCF7F6}0.3832 \\
\quad w/o hysteresis & \cellcolor[HTML]{F5E0DE}0.4299 & \cellcolor[HTML]{F3DAD7}0.4731 & \cellcolor[HTML]{F9ECEB}0.6183 & \cellcolor[HTML]{D4DFEC}\textbf{0.3278} \\
\bottomrule
\end{tabular}

\end{table}

With full-window calibration, the mixture reduces RMSE relative to the
path expert from 0.996 to 0.584~N on Rapid and from 0.706 to 0.377~N on
Irregular (Table~\ref{tab:moe-diagnostics}). The best-performing expert
combination varies with loading conditions: on Irregular, both equal
weights and the mixture without the hysteresis expert achieve lower
RMSE than our full mixture.
The cause is an error in level. With full-window calibration, the
mixture overestimates force on this segment by 0.15~N, and the removals that
help are those that reduce this overestimate. With short-window calibration,
the overestimate is 0.02~N and no removal clearly helps
(Appendix~\ref{app:irregular}).

Figure~\ref{fig:moe-temporal-prediction} illustrates force estimation after
calibration at two sensing locations. Compared with the path expert,
the mixture reduces negative bias between periodic presses
(Figure~\ref{fig:moe-temporal-prediction}c) and overestimation during the
hold in the irregular-loading example
(Figure~\ref{fig:moe-temporal-prediction}d), without further parameter fitting.

\begin{figure}[!t]
    \centering
    \includegraphics[width=\linewidth]{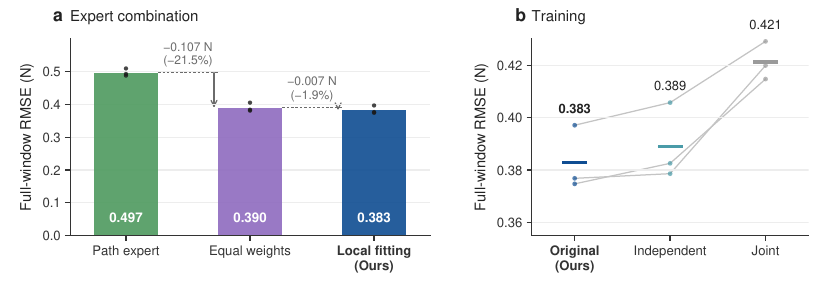}
    \caption{\textbf{Expert combination and continuation training} at $K=3$
    under full-window calibration (RMSE in N).
    \textbf{a,} Path expert, equal-weight mixture, and our mixture with
    locally fitted weights. \textbf{b,} Original model and independent or
    joint continuation from the same checkpoints.}
    \label{fig:moe-training-design}
\end{figure}

\subsection{Ablation analysis}
\label{ssec:moe-contributions}
\label{ssec:moe-training-main}
\label{ssec:moe-design-choices}
\label{ssec:moe-routing-main}

We examine expert combination, local output calibration, and training at
$K=3$. Appendix~\ref{app:design-studies} provides the experimental details.

\paragraph{Expert combination.}
The mixture achieves lower overall RMSE than any individual expert under
both calibration windows (Table~\ref{tab:moe-main}). Removing any expert
increases short-window RMSE, whereas the full-window changes from
removing the static or temporal relaxation expert ($-0.003$ and $-0.007$~N)
lie within their 95\% confidence intervals, and the full mixture remains
lower at 9 and 8 of the 12 locations (Appendix~\ref{app:uncertainty}). The expert
outputs are strongly correlated (0.86--0.97), while their errors are less
so (0.32--0.84). Combining them therefore helps, while removing a single
one changes little.

\paragraph{Local output calibration.}
With full-window calibration, an equal-weight mixture with fitted gain and
offset reduces RMSE from the path expert's 0.497 to 0.390~N. Locally fitting
relative weights further reduces it to 0.383~N
(Figure~\ref{fig:moe-training-design}a). Most of this improvement therefore
comes from combining expert predictions with simple output calibration.
Locally fitted weights give a lower RMSE than equal weights at 10 of
12 locations under both windows. Across locations the fitted proportions
barely change, whereas the overall gain ranges from 1.3 to 3.5. With three
references, calibration therefore mainly sets the gain and offset of each
location (Appendix~\ref{app:coefficients}).
The benefit of local weight fitting depends on the calibration window:
source-learned proportions achieve lower full-window RMSE (0.375~N), while
local fitting achieves the lowest short-window RMSE among the evaluated
combination rules (Table~\ref{tab:moe-routing-design}).

\paragraph{Continuation training.}
Starting from the same final checkpoints, independent continuation yields
lower overall target RMSE than joint continuation under both calibration
windows. Neither improves on the original model
(Figure~\ref{fig:moe-training-design}b;
Table~\ref{tab:moe-training-design}).

\paragraph{Training objective.}
Retraining the four experts with plain regression in place of
Equation~\plaineqref{eq:calibration-aware-training}, all else equal, raises
target RMSE from 0.383 to 0.659~N (full window) and from 0.413 to 0.685~N
(short window), at all 12 locations (Appendix~\ref{app:objective}).

\section{Discussion and Conclusion}
\label{sec:conclusion}

We present a few-shot calibration framework that separates shared response
modeling from local output calibration. Response experts trained independently
on source tactile arrays are reused at new sensing locations, where a few
initial force references calibrate their output combination. After calibration,
all parameters remain fixed while local memory states update from incoming
readings, enabling force estimation under changing loads without further
force references.

Across twelve sensing locations on three tactile arrays excluded from
training, the framework achieves an overall RMSE of 0.383~N under full-window
calibration using three fitting references selected by force.
Calibration itself uses only these three (time, force) pairs, and
references taken at preset times give 0.426~N. Under this setting, combining expert predictions with simple
gain-and-offset calibration accounts for most of the improvement over the
path expert. The additional benefit of local weight fitting depends on the
calibration window. With three references, calibration mainly sets the
gain and offset of each location. Training the experts for prediction after
calibration gives a 42\% lower target error than plain regression.

Future work should evaluate transfer across more tactile arrays and different
tactile sensor types, long-term operation, and calibration reuse when reading
histories are interrupted or incomplete.

\subsection*{AI use statement}
Generative AI tools were used to polish the language of the manuscript
after the authors had drafted it and to assist with literature searches.
Numerical results are verified using recorded data and the experimental
code; no experimental data were generated by AI. The authors review
AI-assisted content and take responsibility for all claims, citations,
equations, code, and research artifacts.

\subsection*{Reproducibility statement}
Sections~\ref{sec:problem}--\ref{sec:experiments} and
Appendices~\ref{app:target-details}--\ref{app:additional-analyses} describe the
task, model, calibration procedure, and evaluation protocol. The
recordings, source and target splits, training configurations, model
checkpoints, calibration reference indices, and code for preprocessing,
synchronization, training, and evaluation will be released at
\url{https://github.com/gong-bo/touch-has-memory}.

\clearpage
\appendix
\raggedbottom
\section{Additional experimental details}
\label{app:target-details}

\subsection{Preprocessing and evaluation conventions}
\label{app:implementation}

\paragraph{Acquisition and synchronization.}
An Instron 5969 with a 50~N load cell records force and extension at 10~Hz.
A BMD-380 board records tactile readings and auxiliary analog force and
extension signals on an independent clock. The auxiliary signals provide
offline synchronization with the Instron and are excluded from predictor
inputs. We interpolate reference force at aligned tactile timestamps
within the Instron recording range.

\paragraph{Physical arrays, sensing locations, and repeat recordings.}
Each tactile array contains 48 sensing elements (taxels). Evaluation covers
19 recordings from twelve tested sensing locations across three physical arrays.
Each recording receives its own initial calibration.

\paragraph{Electrical preprocessing.}
We use only tactile matrix frames and a fixed channel per recording.
The full channel sequence receives a trailing three-frame median filter
at the native frame rate, then is sampled on a 5~Hz grid without
electrical interpolation.
State initialization and continuous history processing follow
Appendix~\ref{app:expert-features}. Force predictions are not clipped,
and force references are not used to adjust the electrical zero.

\paragraph{Calibration-window definitions.}
The full initial calibration window ends at 120~s, except in one shorter
recording, where it ends at 50~s. Contact is confirmed when three
consecutive valid reference-force samples exceed 0.1~N. The short window
begins at this confirmation time and ends 30~s later or at the full-window
cutoff, whichever comes first. Within either window, fitting references
are selected at evenly spaced ranks among valid samples with force above
0.1~N, ordered by time.

\paragraph{Time-based selection.}
Time-based selection (Table~\ref{tab:baselines}) places references at fractions
$(j+\eta)/3$ of the full-window duration, measured from the recording
origin, for $j=0,1,2$. We select $\eta=0.5$ from
$\{0.1,0.3,0.5,0.7,0.9\}$ by equal-array RMSE on four held-out source
arrays using existing leave-one-array-out checkpoints (seed 0), then
freeze the schedule. Each reference uses the first processed frame at or
after its scheduled time, without force thresholds, contact detection,
or replacement. All 57 values are available, including 20 at or below
0.1~N. Models, calibration settings, and preprocessing remain unchanged,
including offline synchronization and force interpolation. The three
references count processed calibration values, not total physical
force acquisitions.

\subsection{Baseline implementations and source selection}
\label{app:baseline-details}

All baselines use the same target electrical inputs as our method.
As for our method, configurations are selected by source validation RMSE under full-window
calibration at $K=16$, except D\_Former, which uses a checkpoint
selected on source data in an earlier run. Checkpoints and source-selected calibration
strengths remain fixed across target $K=1,\ldots,32$, including the
$K=3$ main comparison; no target tuning is performed.

\paragraph{Classical PI.}
The PI model combines a linear term, eight play operators, and an offset,
with nonnegative linear and play coefficients. The play thresholds are
logarithmically spaced from 0.05 to 2 in normalized electrical units.
Source fitting uses ridge strength 0.01; target calibration uses constrained
ridge centered on the source coefficients, with strengths 0.01 and 1 for
full and short windows, respectively.

\paragraph{Raw-signal GRU and concatenated-feature models.}
The raw-signal GRU has 32 hidden units and takes normalized readings,
backward differences, and $\log(1+\Delta\tau)$ as inputs. It is trained
with the calibration-aware objective for 1800 updates at a learning rate
of 0.003. States are propagated from the start of each recording, with
backpropagation truncated to 512 frames. Ridge strengths for affine
calibration are $10^{-6}$ and $10^{-3}$ for full and short windows,
respectively; last-layer adaptation uses $10^{-3}$ for both.

The concatenated-feature models use 36 features: four shared features and
eight from each of the four feature banks. All models use the
calibration-aware objective. Both MLP variants have 64 hidden units and
train for 900 updates at a learning rate of 0.003. Both GRU variants have
32 hidden units; the affine-calibration variant uses 300 updates at a
learning rate of 0.01, while the last-layer variant uses 1800 updates at
0.003. Affine calibration fits an output gain and offset. Last-layer
adaptation fits only the output head using ridge regularization centered
on its source weights. Ridge strengths are $10^{-3}$ for MLP affine
calibration, $10^{-2}$ and $10^{-3}$ for GRU affine calibration under full
and short windows, respectively, and $10^{-2}$ for last-layer adaptation
of both models.

\paragraph{TDNN with optimal transport.}
We follow the public implementation of \citet{kim2020adaptive}, using
15-step delay windows, dense layers of widths 120, 70, 35, and 1, and
Earth Mover's Distance transport. The model is trained with Adam at a
learning rate of $10^{-4}$ for 3000 updates, selected on source data.
OT adaptation uses target electrical windows only from the initial
calibration interval, without target force labels. An additional
$K$-reference variant fits an affine output mapping with ridge strength 0.1,
selected on source data by mean RMSE over $K=1,\ldots,32$.

\paragraph{D\_Former.}
Our D\_Former baseline uses the RoFormer core of \citet{li2026calibration},
with readings and their differences as inputs; cycle-count inputs are
unavailable. The standard model is trained at a learning rate of $10^{-5}$
for 9000 updates, and the tiny model at $10^{-4}$ for 13500 updates.
The main comparison uses a source-selected checkpoint
without target parameter updates. We evaluate standard and tiny versions,
with and without affine calibration; affine calibration uses ridge
strength 0.1 for the standard model, and $10^{-3}$ and 1 for the tiny
model under full and short windows, respectively.

\paragraph{CAVIA.}
Our CAVIA implementation follows the context-only adaptation of
\citet{zintgraf2019cavia}, using a stateful raw-signal GRU and an MLP
conditioned on an eight-dimensional context vector. Source training uses
1800 outer updates at a learning rate of 0.003. Target adaptation performs
five context updates at a learning rate of 1, with all network weights fixed.

\subsection{Additional adaptation variants and location-level comparisons}
\label{app:baseline-results}

Table~\ref{tab:baseline-variants} reports additional adaptation variants
under full- and short-window calibration at $K=3$.

\begin{table}[!htbp]
    \centering
    \small
    \setlength{\tabcolsep}{5pt}
    \caption{Additional adaptation variants of the external baselines at
    $K=3$ (RMSE in N). Full and Short denote the two calibration windows.
    The no-force-label row adapts without target force labels; all other
    rows use the same fitting references as Ours, shown for reference.}
    \label{tab:baseline-variants}
    \begin{tabular}{llrr}
\toprule
Method & Adaptation & Full & Short \\
\midrule
Raw + GRU & Last layer & 0.622 & 1.927 \\
Concat features + MLP & Affine & 0.819 & 1.086 \\
Concat features + GRU & Last layer & 0.919 & 1.400 \\
TDNN + OT & Affine & 1.015 & 1.139 \\
D\_Former & Affine & 1.251 & 1.181 \\
D\_Former (tiny) & No force labels & 0.924 & 0.924 \\
D\_Former (tiny) & Affine & 3.360 & 0.847 \\
\textbf{Ours} & Nonnegative coefficients & \textbf{0.383} & \textbf{0.407} \\
\bottomrule
\end{tabular}

\end{table}

Table~\ref{tab:baseline-location-comparisons} reports paired comparisons
at the 12 sensing locations under full-window calibration.

\begin{table}[!htbp]
    \centering
    \small
    \setlength{\tabcolsep}{5pt}
    \caption{Paired comparisons with each external baseline across the
    12 sensing locations (full window, $K=3$). Columns count the locations
    where our RMSE is lower, higher, or tied. Location scores average
    training seeds and repeat recordings.}
    \label{tab:baseline-location-comparisons}
    \begin{tabular}{lrrr}
\toprule
Baseline & Ours lower & Ours higher & Tied \\
\midrule
Classical PI & 12 & 0 & 0 \\
Raw + GRU & 12 & 0 & 0 \\
Concat features + MLP & 12 & 0 & 0 \\
Concat features + GRU & 12 & 0 & 0 \\
TDNN + OT \citep{kim2020adaptive} & 11 & 1 & 0 \\
D\_Former \citep{li2026calibration} & 12 & 0 & 0 \\
CAVIA \citep{zintgraf2019cavia} & 12 & 0 & 0 \\
\bottomrule
\end{tabular}

\end{table}

\section{Additional method details}
\label{app:method-details}

The static readout has 39 hidden units and each other readout has 16,
giving 1270 shared parameters. Target calibration uses
$\lambda_{\mathrm{tgt}}=1$ for every $K$ under both windows.

\subsection{Feature scales and state initialization}
\label{app:expert-features}

\paragraph{Fixed feature banks.}
Each representation in Section~\ref{ssec:shared-response-experts} has
eight coordinates. Static centers $\xi_k$ are evenly spaced over
$[-2.5,2.5]$. Path scales $\beta_k$ are logarithmically spaced over
$[0.25,16]$, and play thresholds $r_k$ over $[0.05,2]$ in normalized
electrical units. Time constants $T_k$ are logarithmically
spaced over approximately $[0.376,403.504]$~s, with endpoints determined
by source sampling intervals and recording durations. All banks and
scales remain fixed during training and calibration.

\paragraph{Record initialization and continuity.}
At the first recorded sample, both $\Delta\tilde x_{i,1}$ and
$\Delta\tau_{i,1}$ are set to zero. The states preceding that sample
are initialized as $m_{i,0,k}=q_{i,0,k}=0$ and
$p_{i,0,k}=\tilde x_{i,1}$.
States advance through all observed electrical samples, including those
before calibration or without force references, without resets at
calibration-window boundaries or truncation by scoring masks.

\subsection{Source episode sampling and episode-level affine fit}
\label{app:source-calibration-solve}

\paragraph{Episode construction and sampling.}
Episodes start at $0$, $30$, $60$, or $90$~s within $420$~s source blocks
and are sampled uniformly over arrays, recordings within each array, and
episodes within each recording; each takes its references from the first $120$~s or a
contact-triggered window of up to $30$~s within it, using
$K\in\{8,16,32\}$ references selected as in Appendix~\ref{app:implementation},
and draws query times from $\nu_t$ in
Equation~\plaineqref{eq:calibration-aware-training} between $120$~s after
the episode start and the block end.

\paragraph{Episode-level affine fit.}
Fitting references receive equal weights in
Equation~\plaineqref{eq:source-affine-calibration}, with
$\lambda_{\mathrm{src}}=0.01$ and unconstrained gain and offset.

\section{Additional ablation details}
\label{app:design-studies}

These ablations start from the final model and evaluate arrays 7--9 at
$K=3$, with averaging as in Section~\ref{ssec:few-shot-evaluation}.
Source columns report the $K=16$ validation scores. The final model
predates these ablations and is not revised using target results.

\subsection{Expert combination rules}
\label{ssec:moe-routing-design}

With experts fixed, we compare equal proportions, source-learned
proportions (four global logits), and local fitting of four nonnegative
coefficients and an unconstrained offset. Equal and source-learned
proportions also fit a nonnegative gain and an unconstrained offset.
The path expert provides an affine-calibrated single-expert reference.

\paragraph{Training and calibration.}
The four global logits are trained on source calibration/query episodes,
searching learning rates $\{0.001,0.003\}$ and $\{300,600\}$ updates per
source fold. Final training uses 1800 updates, three times the selected
600, at 0.003.
Training minimizes calibrated query MSE plus a 0.001 penalty on deviation
from uniform proportions, using inner calibration strength 0.1 and
16 episodes per batch.

Equal and locally fitted combinations use penalty strength one in the
effective four-coefficient space. For source-learned proportions,
strengths selected at $K=16$ from $\{0.001,0.01,0.1,1\}$ separately by
window are reused at $K=3$; both windows select one. The path expert
uses affine ridge strength 0.01.

Source-learned proportions give the lowest full-window RMSE, while local
fitting gives the lowest short-window RMSE among these rules
(Table~\ref{tab:moe-routing-design}).

\begin{table}[!htbp]
    \centering
    \small
    \setlength{\tabcolsep}{4pt}
    \caption{Expert combination rules at $K=3$ (RMSE in N). Source gives
    source validation RMSE at $K=16$; Full and Short give target RMSE under
    the two calibration windows. A dash marks an unavailable source score.}
    \label{tab:moe-routing-design}
    \begin{tabular}{lrrr}
\toprule
Combination rule & Source & Full & Short \\
\midrule
Path alone (affine) & -- & 0.4972 & 0.5268 \\
Equal proportions & 0.2794 & 0.3904 & 0.4114 \\
Source-learned proportions & 0.2550 & 0.3747 & 0.4174 \\
\textbf{Ours (continuous fitting)} & 0.2719 & 0.3829 & 0.4068 \\
\bottomrule
\end{tabular}

\end{table}

\subsection{Independent versus joint continuation training}
\label{ssec:moe-training-design}

\paragraph{Matched continuation.}
Both arms start from the same final checkpoints and share sampling
schedules and optimizer settings: 300 additional updates per source fold
and 900 per final seed, learning rate 0.001, AdamW weight decay $10^{-4}$,
and gradient-norm clipping at five. Each update uses eight episodes with
64 time-weighted query samples each. Feature banks and scales remain fixed.

Independent continuation uses Equation~\plaineqref{eq:calibration-aware-training}
with inner ridge strength 0.01. Joint continuation keeps the 0.25
uncalibrated expert term and replaces the 0.75 calibrated term with mixture
query MSE, using a uniform coefficient prior and inner strength one.
Gradients pass through the active-set solution of the nonnegative fit,
so the comparison changes both the objective and the inner calibration
problem. All three
models use target calibration strength one under both windows.

Independent continuation has lower target RMSE than joint continuation
under both windows, but neither improves on the final model
(Table~\ref{tab:moe-training-design}). This comparison
evaluates continuation from the final checkpoints, not training from scratch.

\begin{table}[!htbp]
    \centering
    \small
    \setlength{\tabcolsep}{4pt}
    \caption{Independent and joint continuation training at $K=3$
    (RMSE in N). Columns are as in Table~\ref{tab:moe-routing-design}.
    The final model receives no additional training.}
    \label{tab:moe-training-design}
    \begin{tabular}{lrrr}
\toprule
Training & Source & Full & Short \\
\midrule
\textbf{Final model} & 0.2719 & 0.3829 & 0.4068 \\
Independent continuation & 0.2643 & 0.3890 & 0.4128 \\
Joint continuation & 0.2605 & 0.4212 & 0.4594 \\
\bottomrule
\end{tabular}

\end{table}

\section{Sensor and data description}
\label{app:sensor-data}

\subsection{Sensor hardware}
\label{app:hardware}
\begin{figure}[!t]
    \centering
    \includegraphics[width=0.72\linewidth]{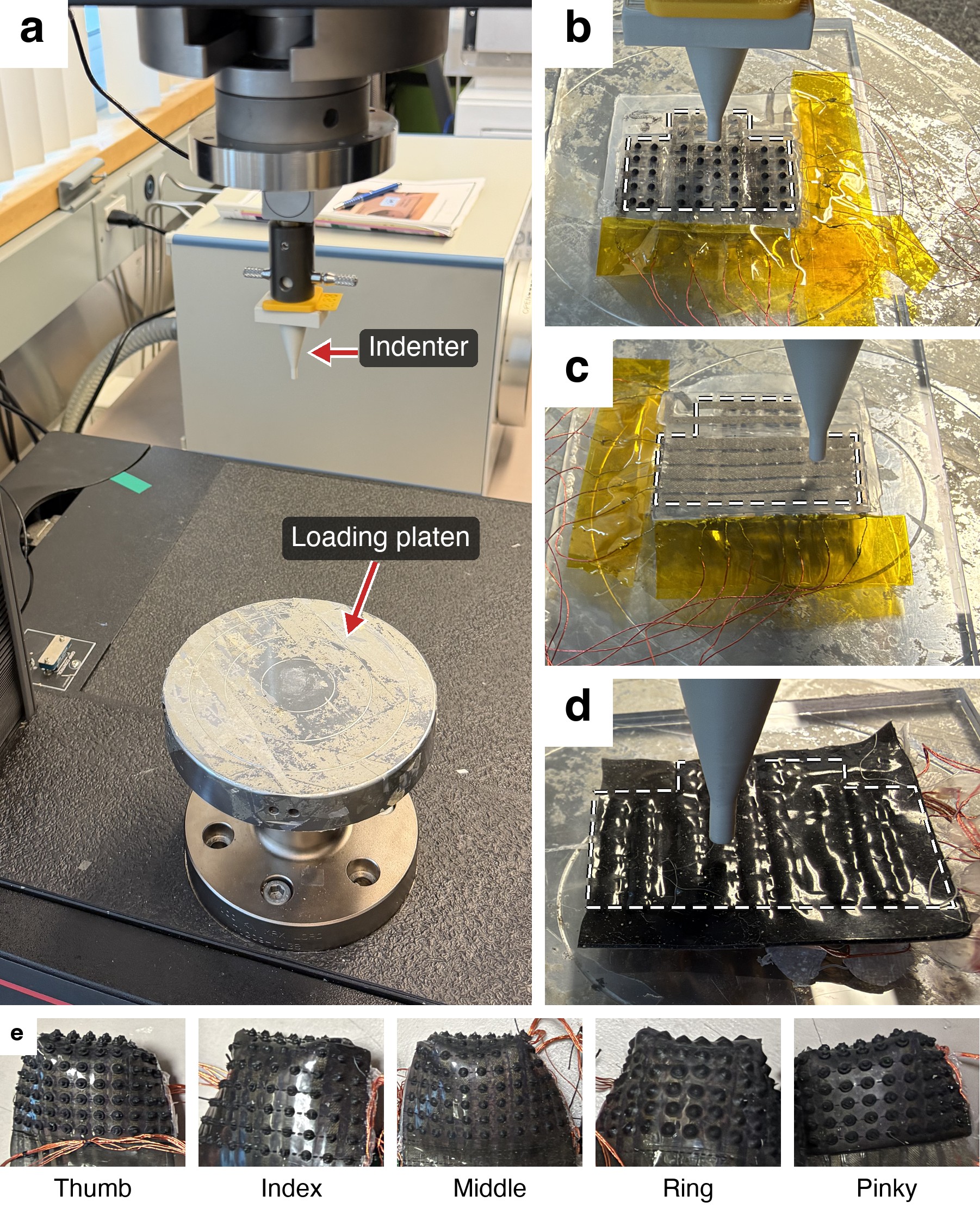}
    \caption{Test setup and sensors. \textbf{a,} Testing machine (Instron
    5969) with the indenter above the loading platen. \textbf{b--d,} Three of
    the tactile arrays used to collect the data in this paper, under the
    indenter. Dashed lines outline the sensing area of each array. Force is
    applied to one sensing element at a time.
    \textbf{e,} Tactile arrays of this type from our production line, one
    for each finger of a hand.}
    \label{fig:hardware}
\end{figure}

Each array is a piezoresistive tactile sensor made of a commonly used
conductive fabric placed between two electrode layers, a construction that
is well suited to production at scale. The sensing elements
lie on a $7\times8$ grid with a pitch of 3.5~mm. The two upper corners, each
a $2\times2$ block, are left out, which gives 48 sensing elements. The array is about 4~cm by 3~cm and covers the whole finger, including the
fingertip and its sides. The digital reading is the ADC readout. It
follows the resistance of the sensing element and increases with the applied
force. Our customized PCB supports about 1{,}200 frames per second
for one tactile sensor. In the target recordings, tactile frames were logged at
about 60 frames per second and then sampled at 5~Hz
(Appendix~\ref{app:implementation}). Force is applied to one sensing element
at a time with a plastic indenter that has a flat tip of 3~mm diameter and
is mounted on the testing machine (Figure~\ref{fig:hardware}).

\subsection{Target recordings}
\label{app:target-data}
\begin{figure}[!htbp]
    \centering
    \includegraphics[width=\linewidth]{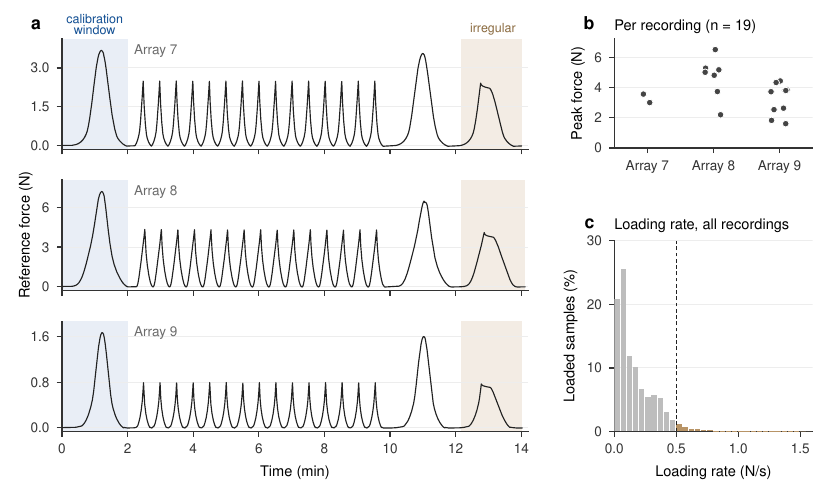}
    \caption{Target recordings. \textbf{a,} Reference force in one recording
    from each target array. Blue shading marks the full calibration window
    and brown shading the irregular-loading segment. \textbf{b,} Peak force in
    the evaluated part of each of the 19 recordings. \textbf{c,} Loading rate
    on loaded samples, measured as the absolute force change over one second
    and pooled over all recordings. The dashed line marks the Rapid threshold,
    and the brown bars are the Rapid subset.}
    \label{fig:target-data}
\end{figure}

Figure~\ref{fig:target-data} summarizes the 19 target recordings. Peak
force in the evaluated part ranges from 1.6 to 6.5~N across recordings
(median 3.8~N). On loaded samples, the absolute force change over one second
has a median of 0.11~N/s, a 95th percentile of 0.46~N/s, and a maximum of
1.50~N/s. The Rapid subset contains 3.7\% of the loaded samples. At 5~Hz,
consecutive samples therefore differ by at most 0.3~N. The 5~Hz rate is set
in preprocessing, because the reference force is recorded at 10~Hz, and it
is not a limit of the hardware. The full-window RMSE
of 0.383~N corresponds to 10.2\% of the peak force of each recording on
average (6.7\% to 21.6\% across recordings). For CAVIA the corresponding
figure is 17.7\% (10.3\% to 25.4\%).

\subsection{What calibration requires}
\label{app:calibration-requirements}
The calibration step uses exactly $K$ (time, force) pairs. In our experiments
the continuous force recording serves two other purposes. It is the ground
truth for evaluation, and under force-based selection it is also used to
detect contact and to select the references. Time-based selection removes
the second purpose. To test how accurately the pairs must be known, we
perturb only the three references and keep everything else fixed (frozen
experts, $\lambda_{\mathrm{tgt}}=1$). A timing error means that the force
value is read that many seconds before or after the tactile frame it is
paired with. It is either a constant offset shared by all three references
or drawn independently for each. Random perturbations use 50 draws per
recording and seed. Table~\ref{tab:perturbed-references} shows that timing
errors of $\pm2$~s increase RMSE by at most 0.015~N and force noise of
0.2~N by at most 0.006~N. In practice, three readings of a hand-held force
gauge, with time stamps accurate to about a second, are therefore enough.
A constant scale error of the force gauge carries
over to the estimates.

\begin{table}[!htbp]
    \centering\small
    \caption{Perturbing the three references (ours, $K=3$, full window; RMSE
    in N). Ranges give the two signs of the error.}
    \label{tab:perturbed-references}
    \begin{tabular}{@{}lcc@{}}
\toprule
Perturbation of the three references & Force-based selection & Time-based selection \\
\midrule
None (as in the paper) & 0.383 & 0.426 \\
Constant timing error, $\pm$0.5 s & 0.382--0.383 & 0.419--0.434 \\
Constant timing error, $\pm$1 s & 0.379--0.383 & 0.414--0.438 \\
Constant timing error, $\pm$2 s & 0.379--0.386 & 0.406--0.441 \\
Independent timing error per reference, uniform $\pm$1 s & 0.382 & 0.427 \\
Independent timing error per reference, uniform $\pm$2 s & 0.382 & 0.426 \\
Force noise, SD 0.05 N & 0.383 & 0.426 \\
Force noise, SD 0.2 N & 0.388 & 0.432 \\
Force scale error, $\pm$5\% & 0.373--0.398 & 0.426--0.429 \\
Force scale error, $\pm$10\% & 0.370--0.417 & 0.431--0.435 \\
Timing $\pm$0.5 s and force noise 0.05 N together & 0.383 & 0.426 \\
\midrule
\emph{For comparison, CAVIA with exact references} & \emph{0.657} & \emph{0.604} \\
\bottomrule
\end{tabular}

\end{table}

\section{Uncertainty and paired comparisons}
\label{app:uncertainty}

\begin{figure}[!htbp]
    \centering
    \includegraphics[width=\linewidth]{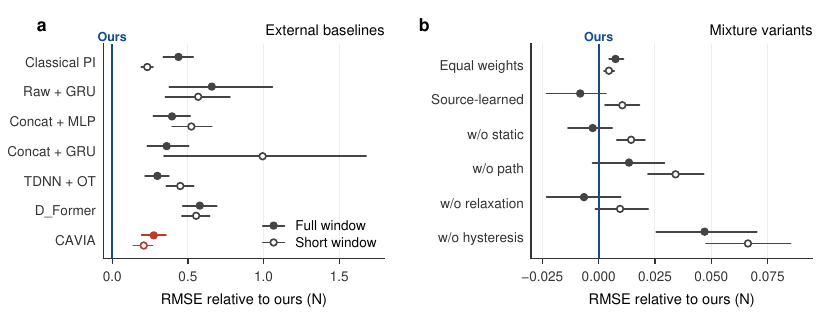}
    \caption{RMSE relative to our method at $K=3$. Points are array-equal
    differences and bars are 95\% bootstrap intervals. Filled and open
    markers denote full- and short-window calibration, and the vertical line
    marks our method. \textbf{a,} External baselines of
    Table~\ref{tab:baselines}, with CAVIA in red. \textbf{b,} Mixture
    variants.}
    \label{fig:paired-ci}
\end{figure}

RMSE is aggregated as in Section~\ref{ssec:few-shot-evaluation}. Confidence
intervals are 95\% percentile bootstrap intervals from 10{,}000 replicates in
which the three training seeds and the sensing locations (within each array)
are resampled jointly. Differences between two methods are computed on the
same replicates and are therefore paired. $p$-values are two-sided Wilcoxon
signed-rank tests over the 12 locations. Seed SD is the standard deviation of
the array-equal RMSE across the three seeds. The classical PI model is
deterministic and has no seed SD. Table~\ref{tab:ci-baselines} extends Table~\ref{tab:baselines},
Table~\ref{tab:ci-variants} extends Table~\ref{tab:moe-main} and
Table~\ref{tab:moe-routing-design}, and Figure~\ref{fig:paired-ci} shows the
paired differences.

\begin{table}[!htbp]
    \centering
    \caption{External baselines at $K=3$ with 95\% confidence intervals
    (RMSE in N). $\Delta$ is the baseline's RMSE minus ours. ``Ours wins at''
    counts the sensing locations at which our RMSE is lower.}
    \label{tab:ci-baselines}
    \resizebox{\linewidth}{!}{\begin{tabular}{@{}lcccccc@{}}
\toprule
& \multicolumn{2}{c}{Full window} & \multicolumn{2}{c}{Short window} & Ours wins at & Seed SD \\
\cmidrule(lr){2-3}\cmidrule(lr){4-5}
Method & RMSE [95\% CI] & $\Delta$ vs Ours [95\% CI] & RMSE [95\% CI] & $\Delta$ vs Ours [95\% CI] & full / short & full / short \\
\midrule
Classical PI & 0.821 [0.690, 0.950] & $+0.438$ [$+0.338$, $+0.534$] & 0.638 [0.534, 0.750] & $+0.231$ [$+0.192$, $+0.269$] & 12/12, 12/12 & -- / -- \\
Raw + GRU & 1.041 [0.718, 1.458] & $+0.658$ [$+0.378$, $+1.059$] & 0.975 [0.762, 1.186] & $+0.568$ [$+0.351$, $+0.778$] & 12/12, 12/12 & 0.373 / 0.158 \\
Concat features + MLP & 0.778 [0.611, 0.941] & $+0.395$ [$+0.272$, $+0.515$] & 0.930 [0.727, 1.143] & $+0.523$ [$+0.396$, $+0.657$] & 12/12, 12/12 & 0.112 / 0.026 \\
Concat features + GRU & 0.743 [0.593, 0.897] & $+0.360$ [$+0.232$, $+0.505$] & 1.401 [0.767, 2.113] & $+0.994$ [$+0.342$, $+1.677$] & 12/12, 12/12 & 0.113 / 0.673 \\
TDNN + OT & 0.681 [0.622, 0.759] & $+0.298$ [$+0.217$, $+0.374$] & 0.857 [0.814, 0.901] & $+0.450$ [$+0.357$, $+0.538$] & 11/12, 11/12 & 0.001 / 0.009 \\
D\_Former & 0.961 [0.810, 1.111] & $+0.579$ [$+0.467$, $+0.690$] & 0.961 [0.815, 1.111] & $+0.555$ [$+0.461$, $+0.643$] & 12/12, 12/12 & 0.021 / 0.021 \\
CAVIA & \underline{0.657 [0.537, 0.775]} & $+0.275$ [$+0.195$, $+0.354$] & \underline{0.615 [0.505, 0.733]} & $+0.208$ [$+0.139$, $+0.266$] & 12/12, 12/12 & 0.083 / 0.069 \\
\midrule
\textbf{Ours} & \textbf{0.383 [0.318, 0.451]} & -- & \textbf{0.407 [0.319, 0.504]} & -- & -- & 0.012 / 0.013 \\
\bottomrule
\end{tabular}
}
\end{table}

\begin{table}[!htbp]
    \centering
    \caption{Mixture variants at $K=3$. $\Delta$ is the variant's RMSE minus
    ours (N); positive values mean ours is lower.}
    \label{tab:ci-variants}
    \resizebox{\linewidth}{!}{\begin{tabular}{@{}lcccccc@{}}
\toprule
& \multicolumn{3}{c}{Full window} & \multicolumn{3}{c}{Short window} \\
\cmidrule(lr){2-4}\cmidrule(l){5-7}
Variant & $\Delta$ vs Ours [95\% CI] & Ours wins at & $p$ & $\Delta$ vs Ours [95\% CI] & Ours wins at & $p$ \\
\midrule
Equal weights (gain + offset fitted) & $+0.007$ [$+0.005$, $+0.011$] & 10/12 & 0.005 & $+0.005$ [$+0.002$, $+0.007$] & 10/12 & 0.012 \\
Source-learned proportions & ${-}0.008$ [${-}0.023$, $+0.003$] & 8/12 & 0.339 & $+0.011$ [$+0.003$, $+0.018$] & 11/12 & 0.012 \\
w/o static & ${-}0.003$ [${-}0.014$, $+0.006$] & 9/12 & 0.266 & $+0.014$ [$+0.008$, $+0.021$] & 11/12 & 0.002 \\
w/o path & $+0.013$ [${-}0.003$, $+0.029$] & 9/12 & 0.052 & $+0.034$ [$+0.022$, $+0.047$] & 11/12 & 0.001 \\
w/o temporal relaxation & ${-}0.007$ [${-}0.023$, $+0.010$] & 8/12 & 0.301 & $+0.010$ [${-}0.001$, $+0.022$] & 11/12 & 0.012 \\
w/o hysteresis & $+0.047$ [$+0.026$, $+0.070$] & 11/12 & 0.002 & $+0.066$ [$+0.048$, $+0.085$] & 12/12 & $<$0.001 \\
Path expert alone & $+0.114$ [$+0.041$, $+0.196$] & 9/12 & 0.021 & $+0.120$ [$+0.073$, $+0.171$] & 10/12 & 0.009 \\
\bottomrule
\end{tabular}
}
\end{table}

\section{Additional analyses}
\label{app:additional-analyses}

\subsection{Reference budget under the short window}
\label{app:short-window}
\begin{figure}[!htbp]
    \centering
    \includegraphics[width=\linewidth]{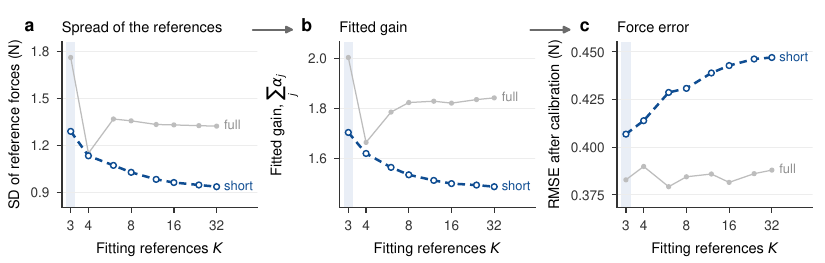}
    \caption{Reference budget under the two calibration windows
    ($\lambda_{\mathrm{tgt}}=1$, array-equal means). \textbf{a,} Standard
    deviation of the reference forces. \textbf{b,} Fitted overall gain.
    \textbf{c,} RMSE after calibration. Dashed blue lines show the short
    window and grey lines the full window. The shaded band marks $K=3$.}
    \label{fig:short-window}
\end{figure}

Equation~\plaineqref{eq:few-shot-calibration-objective} fits five parameters
from $K$ references. Its prior of equal weights, unit gain, and zero offset
has a strength $\lambda_{\mathrm{tgt}}=1$ that is fixed for every $K$.
Because the expert outputs are strongly correlated
(Appendix~\ref{app:coefficients}), the references mainly determine the overall
gain, and how far the gain moves from the prior depends on how much the
reference forces differ. The short window ends 30~s after contact. In 18 of
the 19 recordings this is before the first press reaches its peak (8~s
before, on average), so the window covers only the initial loading ramp, up
to 81\% of the peak of that press on average. Every reference set with $K\ge3$ spans the same
29~s and the same force range. Rank-spaced selection with $K=3$ takes the
onset, middle, and end of the ramp. A larger $K$ fills in intermediate
forces, so the spread of the reference forces falls, the data term has less
leverage relative to the prior, and the fitted gain shrinks
(Figure~\ref{fig:short-window} and Table~\ref{tab:short-window}). The gain
decreases from $K=3$ to $K=16$ at all 12 locations, and RMSE increases at 11.
In the full window, which contains the complete press, the gain and RMSE are
stable for $K\ge3$. As a diagnostic on the target arrays,
$\lambda_{\mathrm{tgt}}=0.1$ reverses the short-window trend (0.459~N at
$K=3$, 0.411~N at $K=16$). All reported results keep the source-selected
$\lambda_{\mathrm{tgt}}=1$.

\begin{table}[!htbp]
    \centering\small
    \caption{Reference spread, fitted gain, and error versus $K$
    ($\lambda_{\mathrm{tgt}}=1$).}
    \label{tab:short-window}
    \begin{tabular}{@{}rcccccc@{}}
\toprule
& \multicolumn{4}{c}{Short window} & \multicolumn{2}{c}{Full window} \\
\cmidrule(lr){2-5}\cmidrule(l){6-7}
$K$ & SD of reference forces (N) & Fitted gain & Bias (N) & RMSE (N) & Fitted gain & RMSE (N) \\
\midrule
3 & 1.29 & 1.70 & ${-}0.011$ & 0.407 & 2.00 & 0.383 \\
8 & 1.03 & 1.53 & ${-}0.055$ & 0.431 & 1.82 & 0.384 \\
16 & 0.96 & 1.50 & ${-}0.064$ & 0.443 & 1.82 & 0.382 \\
32 & 0.94 & 1.49 & ${-}0.067$ & 0.447 & 1.84 & 0.388 \\
\bottomrule
\end{tabular}

\end{table}

\subsection{Fitted coefficients across locations}
\label{app:coefficients}
At $K=3$ with the full window, the proportions $\alpha_j/\sum_j\alpha_j$
stay within narrow bands across the 12 locations (static 0.18--0.22, path
0.25--0.30, temporal relaxation 0.20--0.25, hysteresis 0.27--0.33), whereas
the overall gain ranges from 1.34 to 3.54 and the offset from 0.08 to
0.69~N. With three references, the data mainly determine the gain and
offset of a location, while the regularizer keeps the proportions near
uniform. On
the evaluated samples the pairwise correlation between expert outputs is 0.86
to 0.97, while the correlation between their errors, after each expert's own
best affine map to force, is 0.32 to 0.84.

\subsection{The irregular segment}
\label{app:irregular}
With full-window calibration, equal weights and the mixtures without the
static, path, or hysteresis expert have lower RMSE than the full mixture on
the irregular segment (Table~\ref{tab:moe-main}). The mixture overestimates
force on this segment by 0.15~N on average, and these three removals reduce
the overestimate to 0.08--0.12~N. Removing the temporal relaxation expert
leaves it at 0.16~N and does not lower RMSE. With short-window calibration the
overestimate is 0.02~N, removing the hysteresis or temporal relaxation expert
increases RMSE on this segment by 0.049 and 0.034~N, and the other two
changes are within their 95\% confidence intervals. The differences on this segment
are therefore differences in level, which the three references set through
the gain and offset.

\subsection{Calibration-aware versus plain-regression training}
\label{app:objective}
We retrained the four experts from a common initialization in two arms that
differ only in the loss. One arm uses
Equation~\plaineqref{eq:calibration-aware-training}, and the other uses plain
regression on the normalized force. Architectures, feature banks, source episodes, sampling
schedule, readout initialization (linear coefficients from a ridge regression
on the source arrays), optimizer (AdamW, learning rate 0.003, weight decay
$10^{-4}$, gradient-norm clipping at five), 32 query samples per update,
1{,}800 updates, and seeds are identical and were fixed before evaluation.
Target evaluation is unchanged. Table~\ref{tab:objective} shows that
calibration-aware training lowers target RMSE by 0.276~N (full window) and 0.272~N (short window),
at all 12 locations. The regression-trained experts reach a lower
uncalibrated training error on the source arrays for every expert, and their
disadvantage on the targets grows with training (0.069, 0.201, and 0.276~N
after 450, 900, and 1{,}800 updates, full window). Over
$\lambda_{\mathrm{tgt}}\in\{0.01,0.1,1,10\}$ the regression arm is best at
$\lambda_{\mathrm{tgt}}=1$. The calibration-aware arm reproduces the
submitted experts to within 0.007~N.

\begin{table}[!htbp]
    \centering\small
    \caption{Training objective of the experts (matched retraining, $K=3$,
    RMSE in N on the target arrays). The last row is the submitted model,
    trained earlier with the same objective.}
    \label{tab:objective}
    \resizebox{\linewidth}{!}{\begin{tabular}{@{}lccc@{}}
\toprule
How the experts are trained & Full window RMSE [95\% CI] & Short window RMSE [95\% CI] & Seed SD (full / short) \\
\midrule
Plain regression & 0.659 [0.551, 0.774] & 0.685 [0.573, 0.805] & 0.028 / 0.031 \\
\textbf{Our training objective (Eq.~9)} & \textbf{0.383 [0.315, 0.454]} & \textbf{0.413 [0.317, 0.519]} & \textbf{0.007 / 0.012} \\
\midrule
Improvement from our objective & 0.276~N (42\% lower), better at 12/12 & 0.272~N (40\% lower), better at 12/12 & \\
\midrule
\emph{Model reported in the paper, for comparison} & \emph{0.383} & \emph{0.407} & \emph{0.012 / 0.013} \\
\bottomrule
\end{tabular}
}
\end{table}

\subsection{Source validation versus target error of the concatenated-feature models}
\label{app:concat-gap}
The concatenated-feature baselines receive the 36 features of the four
banks, use the calibration-aware objective, and are adapted through a gain and
offset or through their output layer (65 parameters for the MLP). On
leave-one-array-out validation across the four source arrays ($K=16$, full
window), the MLP with last-layer adaptation reaches 0.183~N and our mixture
0.272~N. On the three target arrays at the same $K$ the order reverses
(0.553 versus 0.382~N), and at $K=3$ the values are 0.778 and 0.383~N. The
seed standard deviations are 0.112 and 0.012~N. All nine source recordings are
periodic cyclic loading (50 to 101 cycles), whereas the target recordings also
contain large single presses and an irregular segment
(Figure~\ref{fig:target-data}). A likely explanation is that a single network
over all features can exploit interactions between memory features that hold
only under the source loading protocols, whereas a readout restricted to one
memory family cannot.

\subsection{An additional array}
\label{app:extra-array}
We evaluated the frozen model on a further tactile array with 48 sensing
elements. This array was not used for training or for selecting the
model. It has two recordings at one sensing location under cyclic
loading, with 50 and 35 cycles, 19.9 and 12.8~min after the calibration
window, and peak forces of 2.3 and 1.4~N. Preprocessing, $K=3$,
$\lambda_{\mathrm{tgt}}=1$, the three seeds, and all baseline checkpoints and
settings are unchanged. D\_Former was not rerun. Table~\ref{tab:extra-array}
shows that our method has the lowest RMSE (6\% and 9\% of the peak force of
the two recordings with the full window). In the longer recording, RMSE in
successive intervals after calibration (0--3, 3--6, 6--9, 9--13, and
13--20~min) is 0.18, 0.13, 0.12, 0.12, and 0.16~N, with a mean error within
0.02~N.

\begin{table}[!htbp]
    \centering\small
    \caption{Additional array at $K=3$ (RMSE in N). All methods use the same
    three references.}
    \label{tab:extra-array}
    \begin{tabular}{@{}lcc@{}}
\toprule
Method & Full window RMSE (N) & Short window RMSE (N) \\
\midrule
Classical PI & 0.237 & 0.405 \\
Raw + GRU & 0.432 & 0.477 \\
Concat features + MLP & 0.309 & 0.528 \\
Concat features + GRU & 0.410 & 0.422 \\
TDNN + OT & 0.770 & 0.491 \\
CAVIA & 0.227 & 0.337 \\
\midrule
\textbf{Ours} & \textbf{0.133} & \textbf{0.178} \\
\bottomrule
\end{tabular}

\end{table}

\end{document}